# An Entity–Criterion–Action graph for cross-specialty SGLT2 inhibitor guidance: knowledge representation and clinical decision support

Shiyao Xie, PhD Candidate [1,2], Pengwei Shao, PhD Candidate [1,2], Xiantong Zou, PhD[3], Ziyue Zhang, PhD Candidate [4], Yundongxu Xiao, MSc Candidate[5], Xiaoyu Sun, PhD[1,2], Jian Du, PhD[1,2*]

Author affiliations

1. Peking University, National Institute of Health Data Science, Beijing, China
2. Peking University Health Science Center, Institute of Medical Technology, Beijing, China
3. Department of Endocrinology and Metabolism, Peking University People’s Hospital, Beijing, China
4. Renal Division, Department of Medicine, Peking University First Hospital, Beijing, China
5. Peking University Ditan Teaching Hospital, Beijing, China

Key Laboratory of Innovative Drug and Device Translation in Endocrine and Metabolic Diseases, Beijing, 100044, China.

*Corresponding author. dujian@bjmu.edu.cn

# ABSTRACT

**Objective.** To represent SGLT2 inhibitor prescribing recommendations from Chinese and international guidance as a computable, provenance-preserving Entity–Criterion–Action (ECA) graph, and to test whether an ECA graph-based computer-interpretable guideline (GCIG) with deterministic rule execution yields reliable patient-level prescribing decisions.

**Methods.** Recommendations from 21 Chinese and 4 international guidance documents were converted into a graph linking clinical entities, patient-state criteria, prescribing actions, and provenance. Cross-guideline differences were analysed within the complete graph. Patient-level evaluation compared GCIG with RAG and LLM-only reasoning across 9 language-model backbones, using 92 real-world decision instances from 77 patients and 36 clinical vignettes.

**Results.** The graph comprised 795 nodes (118 clinical entities, 191 decision criteria, 486 action-bearing rules) and 1,860 typed edges. Cross-guideline analysis revealed marked fragmentation of medication safety knowledge across sources (30 clinical scenarios, none fully covered by a single document) and context-dependent renal prescribing boundaries across indications, treatment states, and regimens. On the real-world instances, GCIG produced 4–12 errors per backbone, compared with 6–42 for LLM-only reasoning and 6–43 for RAG, reducing total errors across all 9 backbones. On the vignettes (324 evaluations per approach), error rates were 7.7% for GCIG, 20.4% for RAG, and 29.3% for LLM-only reasoning; GCIG outperformed both comparators in 8 of 9 backbones.

**Conclusion.** A provenance-preserving ECA graph supports cross-guideline comparison and stable patient-level prescribing decisions. Executing guideline logic deterministically within GCIG rather than inside the language model reduced dependence on model scale while localising residual errors to patient-fact extraction and rule coverage.

# Introduction

Sodium-glucose cotransporter 2 (SGLT2) inhibitors have become foundational therapies across cardiovascular, kidney, and metabolic disease [1-11]. Despite strong evidence and expanding indications, SGLT2 inhibitor uptake remains suboptimal among eligible patients [12-16]. Therapeutic inertia and safety concerns have been identified as barriers to their use [17, 18]. Yet appropriate prescribing involves more than initiating therapy. Clinicians must also determine whether and when to continue, temporarily withhold, or discontinue treatment as patient conditions change. Guidance on these decisions is distributed across cardiology [19, 20], nephrology [21], endocrinology [22], and multidisciplinary guidelines [23]. These decisions depend on factors such as treatment goals, kidney function, current medication use, and the presence of acute illness or other safety concerns. The practical challenge lies not simply in accessing these recommendations, but in integrating and applying them to individual patient states.

Clinical informatics research has long addressed the integration of guideline recommendations and their application to individual patients. Computer-interpretable guidelines (CIGs) represent clinical recommendations as executable logic [24, 25]. The WHO SMART Guidelines and FHIR-based representations promote standardised and reusable guideline knowledge [26, 27]. Building on this foundation, researchers have developed methods for integrating multiple guidelines, managing interactions between recommendations, and generating patient-specific care plans [28-30]. Computable representations also enable structured analysis of the underlying clinical knowledge [31]. However, constructing and maintaining such representations remains labour-intensive. Clinical evaluation of multiguideline systems has often been limited to small sets of simulated cases [29, 30].

Large language models (LLMs) offer new opportunities to access and operationalise guideline knowledge. Retrieval-augmented generation (RAG) provides access to relevant guideline passages [32-34], but leaves much of the interpretation of clinical conditions and recommended actions to the model at inference time. LLM-based guideline parsing offers an alternative by converting narrative recommendations into executable structures [35, 36]. For SGLT2 inhibitors, the challenge is to represent prescribing recommendations from multiple sources in a computable form without losing their clinical context or provenance. Whether explicitly executing structured guideline logic outperforms direct or retrieval-augmented LLM reasoning in patient-level prescribing remains unclear.

Here, we developed an Entity–Criterion–Action (ECA) graph to integrate SGLT2 inhibitor prescribing recommendations from multiple guideline sources into a shared, computable representation (Fig. 1). Using an LLM-assisted construction pipeline with human verification, we linked clinical entities to executable criteria and prescribing actions while preserving the source of each rule. We characterised the graph to examine how prescribing knowledge is distributed across sources and conditioned on clinical factors. To support patient-specific prescribing, we developed an ECA graph-based computer-interpretable guideline (GCIG) framework that separates LLM-based fact extraction from deterministic rule execution, enabling prescribing decisions to be traced to the underlying clinical criteria and guideline recommendations. We evaluated decision performance on real-world clinical cases and decision reliability on controlled clinical vignettes, comparing GCIG against LLM-only and retrieval-augmented approaches across 9 language-model backbones.

# METHODS

## Study design

We conducted a retrospective comparative evaluation of three approaches to guideline-informed SGLT2 inhibitor prescribing: (1) an Entity–Criterion–Action (ECA) graph-based computer-interpretable guideline (GCIG), in which a large language model (LLM) extracted structured patient facts and a deterministic engine executed guideline-derived rules; (2) retrieval-augmented generation (RAG) using guideline recommendations; and (3) LLM-only reasoning without guideline text.

All three approaches were evaluated across the same 9 LLM backbones using identical clinical narratives and reference decisions. The graph was fixed before evaluation. In the GCIG approach, changing the LLM backbone affected only patient-fact extraction.

## Guideline corpus and graph construction

We curated 21 Chinese clinical practice guidelines and consensus documents published from 2023 to 2025 (Supplementary Table S1). To examine the applicability of the ECA representation beyond a single national guideline system, we also incorporated 4 international guidelines:

KDIGO (2024) [21], the relevant sections of the ADA *Standards of Care in Diabetes* (2026) [22], and AHA (2022) and ESC (2026) heart failure guidelines [19, 20].

The ECA graph represents clinical recommendations through three components: clinical entities, decision criteria, and action-bearing rules (Fig. 2). Entities represent clinical concepts such as diseases, laboratory measurements, and medications. Criteria specify verifiable clinical conditions, and rules link combinations of criteria to guideline-specified actions. Equivalent clinical concepts are shared across guideline sources, while individual rules retain their source information and reported recommendation grades, where available (Supplementary Tables S2 and S3).

Recommendations were transformed into the ECA structure using a three-stage LLM-assisted pipeline for clinical concept normalisation, criterion construction, and rule generation. Two reviewers with clinical and data-science expertise checked every extracted knowledge object against its source passage. Any extracted object that deviated from the original recommendation was revised before integration. Detailed graph specifications, extraction procedures, and model configurations are provided in Supplementary Methods S1–S2.

## Graph-based analysis of decision knowledge

We characterised the ECA graph by quantifying its nodes and typed relations and examining the relationships between criteria, actions, and guideline sources. The identified patterns were further examined against the corresponding guideline passages by two reviewers, with discrepancies in interpretation resolved by consensus (Supplementary Methods S3).

# Clinical evaluation datasets

Two complementary datasets were constructed to evaluate clinical decision performance and reliability.

**Real-world case dataset.** The dataset was compiled from two complementary sources of documented routine clinical cases.

The primary source was a Chinese nephrology casebook, New Chapter in Kidney Care: SGLT2 Inhibitor Case Collection[1], developed under a CKD diagnosis and treatment standardisation initiative and released at the 28th Annual Scientific Meeting of the Chinese Society of Nephrology, Chinese Medical Association (CCSN 2025). The casebook was developed and reviewed independently of the present study, with no overlap between its case authors or expert reviewers and the authors of this study. It comprised 33 de-identified clinical cases contributed by 31 hospitals in China. Each case was authored by a nephrologist at the contributing institution and reviewed by a panel of nephrologists. The documented SGLT2 inhibitor treatment decisions were consistent with contemporary Chinese and international clinical guidelines and served as reference decisions for evaluation.

Decision instances were extracted at hospital admission, follow-up visits, and treatment-related adverse events. The casebook contributed 48 decision instances from 33 patients, comprising 32 treatment initiation, 14 continuation, and 2 treatment interruption instances.

To extend coverage of medication safety scenarios, we searched CNKI, Yiigle, the Chinese Medical Journals Database, and PubMed for clinical case reports of SGLT2 inhibitor-associated adverse events. Following deduplication and full-text review, 40 publications describing 44 patients were retained, contributing 44 additional decision instances (Supplementary Table S4 and Supplementary Fig. S1). Seven adverse-event cases involved clinical scenarios not explicitly addressed by the included guidance. These cases were additionally analysed as a subset to examine decision performance.

[1] https://mp.weixin.qq.com/s/YLk9wFOp0yZlnnx0uQDGzA

The resulting real-world dataset comprised 92 decision instances from 77 patients, covering treatment initiation, maintenance, and adverse-event management (Table 1).

**Clinical vignette dataset.** Although the real-world dataset captured routine treatment initiation and adverse-event management, clinically important decision boundaries during treatment maintenance were not systematically represented. We therefore constructed a complementary clinical vignette dataset to enable controlled assessment of decision reliability.

Five clinical domains were identified in consultation with a senior consultant endocrinologist (XZ) and informed by clinical guidelines: initial eGFR decline and acute kidney injury; advanced CKD and maintenance dialysis; urinary tract infection severity; acute illness and volume depletion; and concomitant pharmacotherapy and hyperkalaemia.

A junior physician in nephrology (ZZ) developed prototype vignettes from representative cases in the nephrology casebook, retaining original patient characteristics and clinical histories wherever possible. Selected clinical findings and follow-up conditions were modified to represent clinically relevant decision scenarios. The prototypes and their reference decisions were reviewed by a senior consultant endocrinologist (XZ) for clinical plausibility and guideline concordance. Further variants were generated by modifying non-decisive clinical attributes of the approved prototypes while preserving their reference decisions.

The final dataset comprised 36 vignettes derived from nine source patients (25 continuation and 11 stop instances). Detailed dataset construction procedures are provided in Supplementary Methods S4.

Table 1. Characteristics of the study population.

| Characteristic | CKD cohort (N = 33) | Safety cohort (N = 44) |
| --- | --- | --- |
| Age, years, mean (SD) | 42.8 (13.3) | 53.0 (14.5) |
| Female sex, n (%) | 14 (42.4) | 24 (54.5) |
| Type 2 diabetes | 7 (21.2) | 41 (93.2) |
| CKD (any) | 33 (100.0) | 5 (11.4) |
| Hypertension | 27 (81.8) | 17 (38.6) |
| Heart failure | 2 (6.1) | 7 (15.9) |
| ASCVD | 4 (12.1) | 16 (36.4) |
| eGFR (mL/min/1.73 $m^2$), mean (SD) | 69.5 (28.7) | — |
| eGFR ≥60, n (%) | 20 (60.6) | — |
| eGFR 45–<60, n (%) | 6 (18.2) | — |
| eGFR 30–<45, n (%) | 5 (15.2) | — |
| eGFR <30, n (%) | 2 (6.1) | — |
| UACR (mg/g), median (IQR) | 1127.6 (462.6–3110.0) | — |
| UACR A1 (<30), n (%) | 0 (0.0) | — |
| UACR A2 (30–<300), n (%) | 7 (21.2) | — |
| UACR A3 (≥300), n (%) | 26 (78.8) | — |

eGFR = estimated glomerular filtration rate; UACR = urinary albumin-to-creatinine ratio; ASCVD = atherosclerotic cardiovascular disease; IQR = interquartile range.

# Clinical decision-making approaches

In the GCIG approach, the LLM extracted clinical facts from each patient narrative that were relevant to the criteria defined in the graph. Current clinical findings were distinguished from historical, planned, suspected or negated findings. Only confirmed current facts were used for criterion evaluation, whereas clinical findings not supported by the narrative were treated as unknown. The prescribing rules whose criteria were satisfied were then identified.

When multiple applicable rules recommended different prescribing actions, an action resolution policy was used to determine the final decision. Restrictive actions took precedence over actions supporting treatment initiation or continuation, except when all applicable restrictions concerned glycaemic control alone and an indication for kidney or cardiovascular protection was present. In such cases, the protective indication prevailed. Each decision retained a trace linking patient facts, satisfied criteria, applicable rules, and source recommendations (Supplementary Methods S5).

The RAG approach retrieved relevant recommendation units from the same source corpus used to construct the ECA rules. The LLM generated a prescribing decision based on the clinical narrative and retrieved recommendations. The LLM-only approach generated a decision from the same narrative without guideline text. Detailed comparator configurations are provided in Supplementary Methods S6.

## Evaluation outcomes

Clinical decision performance. Performance was assessed using three clinically relevant error rates: missed initiation, defined as failure to initiate treatment when initiation was indicated; inappropriate discontinuation, defined as interruption or termination of treatment when continuation was indicated; and failure to discontinue, defined as continuation of treatment when interruption or termination was indicated. Each error rate was calculated relative to the number of instances with the corresponding reference decision (Supplementary Methods S7).

# RESULTS

## ECA graph construction and characterisation

The integrated ECA graph comprised 795 nodes, including 118 clinical entities and action targets, 191 decision criteria, and 486 action-bearing rules derived from 21 Chinese guidance documents (425 rules) and 4 international guidelines (61 rules). These nodes were connected by 1,860 typed edges: 1,112 *uses* edges linking rules to triggering criteria, 552 *acts_on* edges linking rules to intervention targets, and 196 *depends* edges linking criteria to underlying clinical entities.

Of the 486 rules, 251 (51.6%) recommended or permitted therapy, 147 (30.2%) restricted it, 51 (10.5%) maintained existing therapy, and 30 (6.2%) adjusted the dose; the remaining 7 (1.4%) concerned monitoring and patient education.

Shared entities and criteria aligned recommendations expressed differently across guideline sources, while individual rules retained their supporting passages, source locations, issuing organisations, publication years, and reported recommendation grades. Graph-based analysis revealed two prominent characteristics of decision knowledge: fragmentation of medication safety knowledge across guideline sources and context-dependent variation in prescribing actions.

## Fragmentation of medication safety knowledge

Of the 402 rules targeting SGLT2 inhibitors, 130 (32.3%) specified restrictive prescribing actions, including avoidance ($n = 58$), contraindication ($n = 31$), discontinuation ($n = 23$), caution (n = 9), and temporary withholding (n = 9). Two authors independently reviewed the guideline recommendations and grouped them into clinical scenarios and safety domains, with discrepancies resolved through discussion. This process yielded 30 clinical scenarios across eight safety domains.

Renal function and kidney disease accounted for the largest number of associated rules (60/130, 46.2%), followed by special populations (20/130, 15.4%) and hepatic function (19/130, 14.6%). Of the 72 criteria, 47 were associated with a single action type and 25 with multiple action types. Twenty-six criteria were shared across two or more source documents.

Safety-related prescribing knowledge was distributed unevenly across guideline sources (Fig. 3a). Individual source documents covered between 1 and 11 clinical scenarios (median 3, IQR 1–6), with no single document addressing all 30 scenarios. Ten scenarios were represented in only one source document. Even after aggregation by clinical specialty or guideline family, 16 of the 30 scenarios (53.3%) were represented in only one source group.

## Context-dependent prescribing decisions in renal impairment

Renal function accounted for the largest group of restrictive rules (60 of 130), and their prescribing directives depended on more than eGFR alone (Fig. 3b). Recommended actions varied not only with eGFR but also with therapeutic indication, treatment state, and treatment regimen.

For cardiorenal protection, all four sources examined supported treatment initiation at an eGFR of at least 20 mL/min/1.73 $m^2$ under their respective eligibility criteria. Below this threshold, initiation was either explicitly restricted or not addressed, whereas continuation was conditionally supported in patients already receiving therapy.

For glycaemic control, prescribing decision boundaries varied across treatment regimens and guideline sources, with thresholds at 20, 25, and 45 mL/min/1.73 $m^2$. At an eGFR of 20–44 mL/min/1.73 $m^2$, for example, treatment initiation was supported for cardiorenal protection but restricted by the oral combination consensus for glycaemic control alone.

Thus, the same eGFR value could correspond to different prescribing actions depending on the accompanying clinical criteria. The ECA graph represented these contextual distinctions through explicit criterion combinations linked to source-specific prescribing actions, rather than reducing renal function-related recommendations to a single prescribing threshold.

## Clinical decision performance in real-world cases

Clinical decision performance varied considerably across language-model backbones, particularly under LLM-only reasoning (Fig. 4). Within the Qwen3 family, smaller models exhibited substantially more missed initiation errors. However, this pattern was not consistent across model families: Qwen3.5-4B produced fewer prescribing errors than Qwen3-32B (11 vs. 19), indicating that performance did not consistently follow model size.

The benefit of retrieval augmentation was also backbone-dependent. Compared with LLM-only reasoning, RAG reduced total prescribing errors in three backbones, produced no change in four, and increased errors in two. Although RAG reduced missed initiation in seven backbones, failure to discontinue increased in seven, indicating a shift in the distribution of prescribing errors rather than uniform improvement.

In contrast, GCIG reduced total prescribing errors across all 9 backbones relative to both comparators and narrowed the cross-backbone error range to 4–12, compared with 6–42 under LLM-only reasoning and 6–43 under RAG. The improvement was greatest in backbones with high baseline error rates: Qwen3-14B and Qwen3-8B accounted for 69.6% of the total error reduction relative to LLM-only reasoning. Although failure to discontinue occurred more frequently than under LLM-only reasoning in 8 backbones—largely reflecting the conservative over-discontinuation tendency of LLM-only models—GCIG substantially reduced overall prescribing errors across all 9 backbones.

A notable difference was observed between the two DeepSeek backbones. Under LLM-only reasoning, DeepSeek-V4.1-Flash had a higher missed initiation rate than DeepSeek-V3.2 (37.5% vs. 6.3%). Review of the generated rationales showed that DeepSeek-V4.1-Flash frequently recognised the relevant eligibility criteria but deferred initiation pending resolution of concurrent clinical conditions, introducing prerequisites not specified in the corresponding guidelines.

Among the seven adverse-event cases involving scenarios not explicitly addressed by the included guidance, GCIG agreed with documented discontinuation decisions in 39 of 63 available outputs. Inspection of rule traces showed that some decisions were supported by broader rules concerning drug intolerance or severe illness, while others were supported by allergy contraindication rules. For the case involving palpitations, which lacked a corresponding rule, GCIG recommended discontinuation in only one of nine outputs.

## Decision errors in clinical vignettes

The 36 clinical vignettes, derived from nine source patients, focused on decisions concerning established therapy. GCIG produced fewer prescribing errors than both comparators in 8 of the 9 backbones, with 4 backbones matching all reference decisions (Fig. 5). Across 324 evaluations per approach, the overall error rates were 7.7% with GCIG, 29.3% with LLM-only reasoning, and 20.4% with RAG. The error pattern observed in the real-world cases persisted: RAG reduced inappropriate discontinuation in eight backbones but increased failure to discontinue in seven relative to LLM-only reasoning.

This trade-off was particularly apparent in advanced CKD and maintenance dialysis (Fig. 5B). LLM-only reasoning produced 37 inappropriate discontinuation errors across 54 evaluations requiring continuation. RAG reduced this count to 5 but failed to discontinue treatment in 15 of the 18 evaluations requiring interruption or discontinuation. GCIG matched all 18 of these reference decisions, although inappropriate discontinuation was more frequent than with RAG (10 vs. 5 errors). In concomitant pharmacotherapy and hyperkalaemia scenarios, where continuation was indicated in all vignettes, inappropriate discontinuation occurred in 23, 6, and 1 of the 90 evaluations under LLM-only reasoning, RAG, and GCIG, respectively (Fig. 5E).

Residual errors under GCIG showed both clinical domain and backbone specificity. Advanced CKD and maintenance dialysis accounted for 10 of the 17 inappropriate discontinuation errors, whereas all 8 failures to discontinue occurred in scenarios involving initial eGFR decline and acute kidney injury or acute illness and volume depletion (Fig. 5A and D). Seven of these 8 errors occurred with Qwen3-8B, the only backbone for which RAG produced fewer total vignette errors than GCIG.

# DISCUSSION

This study demonstrates how cross-specialty clinical guidance can be represented within a shared computational framework for knowledge analysis and clinical decision support. The central contribution of the ECA graph is to preserve the relationship between clinical conditions and prescribing actions while maintaining traceability to the original recommendations.

Previous research has demonstrated the value of computer-interpretable guidelines for identifying differences in terminology, population definitions, and decision logic [31]. Our study extends this perspective to medication decision-making across clinical specialties. Integrating guidelines requires more than harmonising clinical concepts or consolidating recommendations. Recommendations that appear inconsistent when compared at the level of individual thresholds may apply to different therapeutic indications or treatment states. Preserving these contextual distinctions helps differentiate genuine conflicts between recommendations from differences arising from their clinical applicability.

An important distinction in guideline-informed clinical decision support is that between access to clinical knowledge and its execution. The behaviour observed in DeepSeek-V4.1-Flash illustrates that recognising an eligibility criterion does not necessarily lead to the corresponding prescribing action. Similarly, retrieval augmentation may expose the model to both supportive and restrictive recommendations, leaving their applicability and relative priority to generative reasoning. This challenge is related to the difficulty of reconciling biomedical evidence in language models [37]. Rather than requiring the model to interpret guideline logic at inference time, the GCIG framework assigns patient-fact extraction to the language model and criterion evaluation and action selection to a deterministic engine. This separation limits the scope of model-dependent reasoning and makes the basis of individual prescribing decisions inspectable. However, its reliability remains conditional on accurate fact extraction, adequate rule coverage, and appropriate action resolution policies.

The ECA representation may facilitate the maintenance of computable guideline knowledge as clinical evidence evolves. Recent meta-analyses have demonstrated kidney benefits of SGLT2 inhibitors across a broader range of kidney function and albuminuria, supporting reconsideration of existing prescribing criteria [38-40]. If subsequent guidelines revise albuminuria-based eligibility criteria, for example, the corresponding criteria and associated rules in the ECA graph can be updated without reconstructing the entire knowledge representation or retraining the language model. Source provenance enables such changes to be traced to revised recommendations, while deterministic execution allows their effects on prescribing decisions to be examined before implementation.

The GCIG framework may also provide a computational basis for guideline-based decision-making in multimorbidity care, where disease-specific recommendations are often difficult to reconcile [41, 42]. By sharing clinical entities and criteria across medications and disease domains, the framework could enable recommendations from different specialties to be evaluated against a common set of patient facts. Explicit representation of prescribing conditions and actions would help identify potentially competing recommendations, trace their clinical rationale, and support their systematic reconciliation. This provides a foundation for extending guideline-based decision support from individual medications to coordinated treatment regimens, incorporating individual therapeutic goals and patient preferences.

This study has several limitations. Although the two clinical datasets covered complementary prescribing scenarios, they did not exhaust all possible combinations of clinical conditions. The extent to which guideline recommendations can be operationalised depends on the specificity of their clinical conditions, particularly for recommendations that rely on qualitative assessments or clinical judgement. Furthermore, the evaluation focused on guideline-based prescribing decisions rather than broader individualised treatment decisions involving patient preferences and treatment burden.

# CONCLUSION

SGLT2 inhibitor recommendations from 25 guidance documents can be consolidated into a single computable ECA graph in which every rule preserves its clinical conditions, prescribing action, and source passage. Executed deterministically within GCIG, this graph produced 4–12 errors per backbone on 92 real-world decision instances (compared with 6–42 under LLM-only reasoning) and a 7.7% error rate on 36 clinical vignettes (29.3% under LLM-only reasoning), with consistent gains across 9 backbones spanning small open-weight models to frontier systems. This improvement stems from separating patient-fact extraction from rule execution: the language model extracts patient facts, whereas guideline logic is executed as explicit rules, enabling every decision to be traced to its underlying criteria. By keeping clinical conditions, prescribing actions, and source provenance explicit and modular, GCIG provides a transparent foundation for maintaining computable guideline knowledge and scaling decision support to multimorbidity care.

# AUTHOR CONTRIBUTIONS

SX contributed to methodology, data curation, validation of the knowledge graph, and writing of the original draft. PS contributed to original case-report data collection, data curation, and validation of the knowledge graph. ZZ and XZ contributed to clinical vignette datasets, data review, and validation of the knowledge graph. YX contributed to result analysis. XS contributed to funding acquisition. JD contributed to conceptualisation, supervision, writing—review and editing, and funding acquisition.

# FUNDING

This study was funded by the National Key R&D Program for Young Scientists (project No. 2022YFF0712000 to Dr Du) and the Non-communicable Chronic Diseases-National Science and Technology Major Project (2024ZD0524100, 2024ZD0524104, received by X.S).

# COMPETING INTERESTS

The authors declare no competing interests.

# ETHICS STATEMENT

This study used publicly available clinical guidelines and de-identified clinical cases derived from a published nephrology case collection and published adverse-event case reports. A separate clinical vignette dataset was constructed by adapting selected documented cases to represent guideline-relevant decision scenarios. No identifiable patient-level data were accessed.

# DATA AVAILABILITY

The structured decision-instance dataset used for evaluation and the compiled ECA graph are available from the corresponding author on reasonable request.

# CODE AVAILABILITY

Implementations of the ECA graph construction pipeline and the deterministic GCIG inference engine are available at https://github.com/Shiyaoa/guideline2action. Prompts used by the multi-agent pipeline and the baseline conditions are archived in the same repository.

During the preparation of this work, the authors used ChatGPT (OpenAI) for language polishing and formatting checks. The authors reviewed and edited the output as needed and take full responsibility for the content of the published article.

# REFERENCES

[1] Zinman B, Wanner C, Lachin JM, Fitchett D, Bluhmki E, Hantel S, et al. Empagliflozin, Cardiovascular Outcomes, and Mortality in Type 2 Diabetes. N Engl J Med. 2015;373:2117-28.

[2] Neal B, Perkovic V, Mahaffey KW, Zeeuw Dd, Fulcher G, Erondu N, et al. Canagliflozin and Cardiovascular and Renal Events in Type 2 Diabetes. New England Journal of Medicine. 2017;377:644-57.

[3] Rådholm K, Figtree G, Perkovic V, Solomon SD, Mahaffey KW, de Zeeuw D, et al. Canagliflozin and Heart Failure in Type 2 Diabetes Mellitus. Circulation. 2018;138:458-68.

[4] McMurray JJV, Solomon SD, Inzucchi SE, Køber L, Kosiborod MN, Martinez FA, et al. Dapagliflozin in Patients with Heart Failure and Reduced Ejection Fraction. New England Journal of Medicine. 2019;381:1995-2008.

[5] Perkovic V, Jardine MJ, Neal B, Bompoint S, Heerspink HJL, Charytan DM, et al. Canagliflozin and Renal Outcomes in Type 2 Diabetes and Nephropathy. New England Journal of Medicine. 2019;380:2295-306.

[6] Heerspink HJL, Stefánsson BV, Correa-Rotter R, Chertow GM, Greene T, Hou FF, et al. Dapagliflozin in Patients with Chronic Kidney Disease. N Engl J Med. 2020;383:1436-46.

[7] Anker SD, Butler J, Filippatos G, Ferreira JP, Bocchi E, Böhm M, et al. Empagliflozin in Heart Failure with a Preserved Ejection Fraction. New England Journal of Medicine. 2021;385:1451-61.

[8] Bhatt DL, Szarek M, Steg PG, Cannon CP, Leiter LA, McGuire DK, et al. Sotagliflozin in Patients with Diabetes and Recent Worsening Heart Failure. New England Journal of Medicine. 2021;384:117-28.

[9] Jhund PS, Kondo T, Butt JH, Docherty KF, Claggett BL, Desai AS, et al. Dapagliflozin across the range of ejection fraction in patients with heart failure: a patient-level, pooled meta-analysis of DAPA-HF and DELIVER. Nature Medicine. 2022;28:1956-64.

[10] Solomon SD, McMurray JJV, Claggett B, Boer RAd, DeMets D, Hernandez AF, et al. Dapagliflozin in Heart Failure with Mildly Reduced or Preserved Ejection Fraction. New England Journal of Medicine. 2022;387:1089-98.

[11] Voors AA, Angermann CE, Teerlink JR, Collins SP, Kosiborod M, Biegus J, et al. The SGLT2 inhibitor empagliflozin in patients hospitalized for acute heart failure: a multinational randomized trial. Nature Medicine. 2022;28:568-74.

[12] Jalloh MB, Averbuch T, Kulkarni P, Granger CB, Januzzi JL, Zannad F, et al. Bridging treatment implementation gaps in patients with heart failure: JACC focus seminar 2/3. Journal of the American College of Cardiology. 2023;82:544-58.

[13] Forbes AK, Hinton W, Feher MD, Elson W, Joy M, Ordóñez-Mena JM, et al. Implementation of chronic kidney disease guidelines for sodium-glucose co-transporter-2 inhibitor use in primary care in the UK: a cross-sectional study. EClinicalMedicine. 2024;68.

[14] Neuen BL, Jun M, Wick J, Kotwal S, Badve SV, Jardine MJ, et al. Estimating the population-level impacts of improved uptake of SGLT2 inhibitors in patients with chronic kidney disease: a cross-sectional observational study using routinely collected Australian primary care data. The Lancet Regional Health - Western Pacific. 2024;43:100988.

[15] Shin J-I, Xu Y, Chang AR, Carrero JJ, Flaherty CM, Mukhopadhyay A, et al. Prescription Patterns for Sodium-Glucose Cotransporter 2 Inhibitors in U.S. Health Systems. JACC. 2024;84:683-93.

[16] Dixon DL, Salgado TM, Robinson A, Carbone S, Wagner TD, Hyder H, et al. Prescribing patterns of SGLT2 inhibitors and GLP-1 receptor agonists in patients with type 2 diabetes at cardiology, endocrinology, and primary care visits. Mayo Clinic Proceedings. 2025;100:647-56.

[17] Pierce JB, Vaduganathan M, Fonarow GC, Ikeaba U, Chiswell K, Butler J, et al. Contemporary Use of Sodium-Glucose Cotransporter-2 Inhibitor Therapy Among Patients Hospitalized for Heart Failure With Reduced Ejection Fraction in the US: The Get With The Guidelines–Heart Failure Registry. JAMA Cardiology. 2023;8:652-61.

[18] Yi TW, O’Hara DV, Smyth B, Jardine MJ, Levin A, Morton RL. Identifying Barriers and Facilitators for Increasing Uptake of Sodium-Glucose Cotransporter-2 (SGLT2) Inhibitors in British Columbia, Canada, using the Consolidated Framework for Implementation Research. Canadian Journal of Kidney Health and Disease. 2024;11:20543581231217857.

[19] Heidenreich PA, Bozkurt B, Aguilar D, Allen LA, Byun JJ, Colvin MM, et al. 2022 AHA/ACC/HFSA Guideline for the Management of Heart Failure. Journal of the American College of Cardiology. 2022;79:e263-e421.

[20] Køber L, Adamo M, Ruwald A-C, Tomasoni D, Anderson LJ, Andersson C, et al. 2026 ESC Guidelines for the management of heart failure. European Heart Journal. 2026;47:5346-457.

[21] Stevens PE, Ahmed SB, Carrero JJ, Foster B, Francis A, Hall RK, et al. KDIGO 2024 Clinical Practice Guideline for the Evaluation and Management of Chronic Kidney Disease. Kidney International. 2024;105:S117-S314.

[22] American Diabetes Association Professional Practice Committee. Standards of Care in Diabetes—2026. Diabetes Care. 2026;49:S1-S358.

[23] Rossing P, Caramori ML, Chan JCN, Heerspink HJL, Hurst C, Khunti K, et al. KDIGO 2022 Clinical Practice Guideline for Diabetes Management in Chronic Kidney Disease. Kidney International. 2022;102:S1-S127.

[24] Peleg M. Computer-interpretable clinical guidelines: a methodological review. J Biomed Inform. 2013;46:744-63.

[25] Michel JJ, Flores EJ, Dutcher L, Mull NK, Tsou AY. Translating an evidence-based clinical pathway into shareable CDS: developing a systematic process using publicly available tools. Journal of the American Medical Informatics Association. 2021;28:52-61.

[26] Mehl G, Tunçalp Ö, Ratanaprayul N, Tamrat T, Barreix M, Lowrance D, et al. WHO SMART guidelines: optimising country-level use of guideline recommendations in the digital age. The Lancet Digital Health. 2021;3:e213-e6.

[27] Lichtner G, Alper BS, Jurth C, Spies C, Boeker M, Meerpohl JJ, et al. Representation of evidence-based clinical practice guideline recommendations on FHIR. Journal of Biomedical Informatics. 2023;139:104305.

[28] Gencturk M, Laleci Erturkmen GB, Akpinar AE, Pournik O, Ahmad B, Arvanitis TN, et al. Transforming evidence-based clinical guidelines into implementable clinical decision support services: the CAREPATH study for multimorbidity management. Frontiers in Medicine. 2024;11:1386689.

[29] Michalowski M, Rao M, Wilk S, Michalowski W, Carrier M. Using graph rewriting to operationalize medical knowledge for the revision of concurrently applied clinical practice guidelines. Artificial Intelligence in Medicine. 2023;140:102550.

[30] Bottrighi A, Piovesan L, Terenziani P. Supporting physicians in the coordination of distributed execution of CIGs to treat comorbid patients. Artificial Intelligence in Medicine. 2023;135:102472.

[31] Ebben KCWJ, Swinkels ACP, de Kroon CD, Schmeink CE, Koh W-J, van der Hel OL, et al. A Computational Method for Systematic Comparison of Clinical Practice Guidelines. Clinical and Public Health Guidelines. 2026;3:e70071.

[32] Liu S, McCoy AB, Wright A. Improving large language model applications in biomedicine with retrieval-augmented generation: a systematic review, meta-analysis, and clinical development guidelines. J Am Med Inform Assoc. 2025;32:605-15.

[33] Zakka C, Shad R, Chaurasia A, Dalal AR, Kim JL, Moor M, et al. Almanac - Retrieval-Augmented Language Models for Clinical Medicine. Nejm ai. 2024;1:AIoa2300068.

[34] Zhao X, Liu S, Yang S-Y, Miao C. MedRAG: Enhancing Retrieval-augmented Generation with Knowledge Graph-Elicited Reasoning for Healthcare Copilot. Proceedings of the ACM on Web Conference 2025. 2025:4442–57.

[35] Deng R, Martin G, Wang T, Zhang G, Liu Y, Weng C, et al. CPGPrompt: translating clinical guidelines into large language model-executable decision support. Journal of the American Medical Informatics Association. 2026;33:855-62.

[36] Kilic OS, Gurbuz YZ, Yaldiz CO, Nawar A, Haxholli E, Can O, et al. Guideline2Graph: Profile-Aware Multimodal Parsing for Executable Clinical Decision Graphs. arXiv preprint arXiv:260402477. 2026.

[37] Zhang B, Bornet A, Yang R, Liu N, Teodoro D. HealthContradict: Evaluating biomedical knowledge conflicts in language models. npj Digital Medicine. 2026;9:152.

[38] Neuen BL, Fletcher RA, Anker SD, Bhatt DL, Butler J, Cherney DZI, et al. SGLT2 Inhibitors and Kidney Outcomes by Glomerular Filtration Rate and Albuminuria: A Meta-Analysis. JAMA. 2026;335:233-44.

[39] Staplin N, Roddick AJ, Neuen BL, Anker SD, Bhatt DL, Butler J, et al. Effects of Sodium Glucose Cotransporter 2 Inhibitors by Diabetes Status and Level of Albuminuria: A Meta-Analysis. JAMA. 2026;335:220-32.

[40] Gregg LP, Bozkurt B, Navaneethan SD. Time for Broader Adoption of SGLT2 Inhibitors in Clinical Practice? JAMA. 2026;335:217-9.

[41] Han L, Jiang L, Yao M, Xia Y, Yan M, Zhen J, et al. Engagement of primary care physicians in medication decision-making for patients with multimorbidity in China: A cross-sectional study. PloS one. 2026;21:e0344518.

[42] Wang Z, Ziganshina LE, Wang X, Chen Y, Estill J. Guideline-Based Decision-Making in Multimorbidity Care: A Semi-Structured Interview Study. J Evid Based Med. 2026;19:e70181.

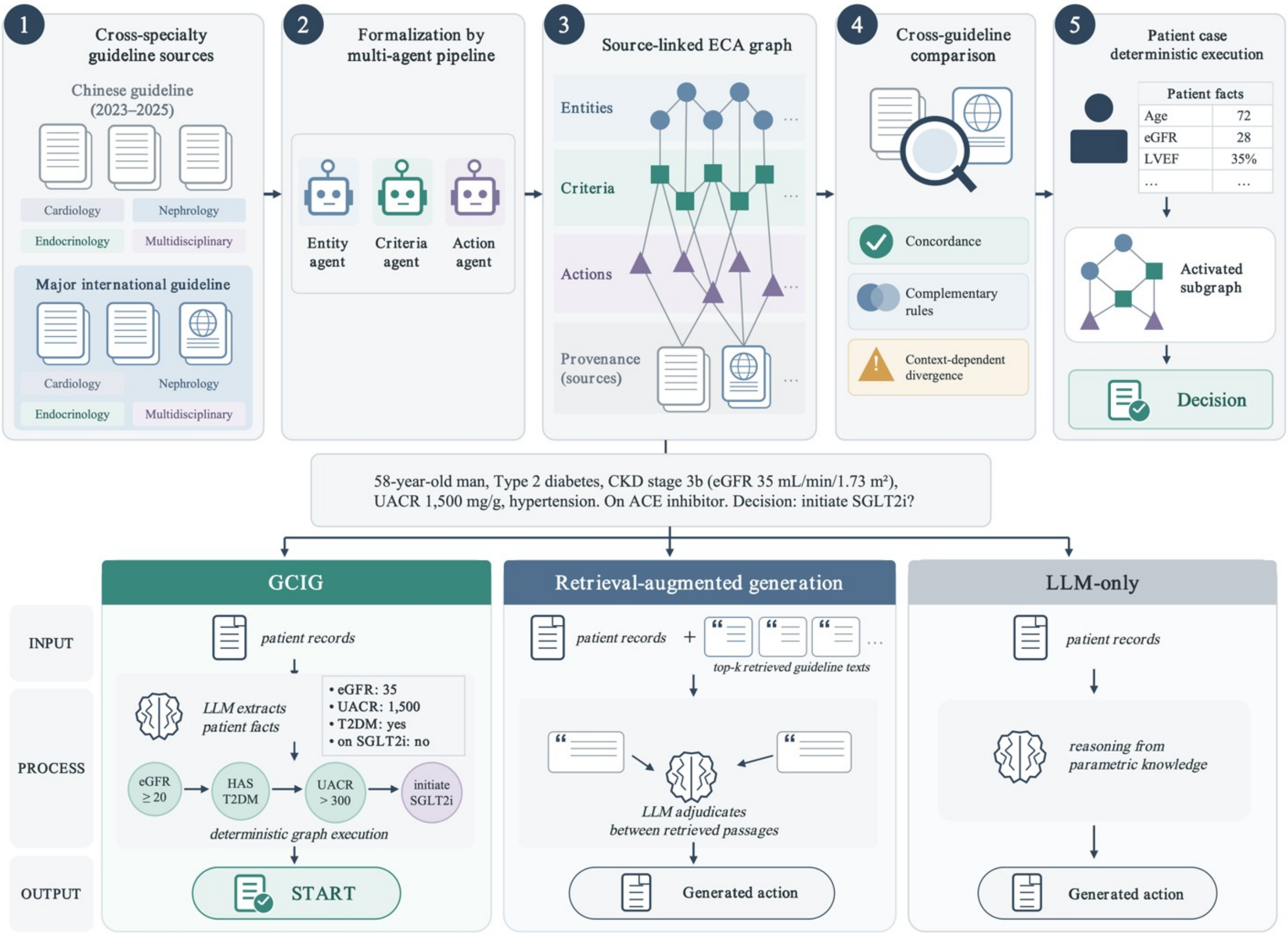

**Fig. 1 | Study framework for source-linked guideline representation and patient-level execution.** 1, Guideline sources (21 Chinese, 4 international). 2, Multi-agent formalisation into executable rules. 3, Source-linked ECA graph. 4, Cross-guideline comparison. 5, Deterministic execution of a patient case. Bottom, the same case under the three evaluated pipelines with input, process and output.

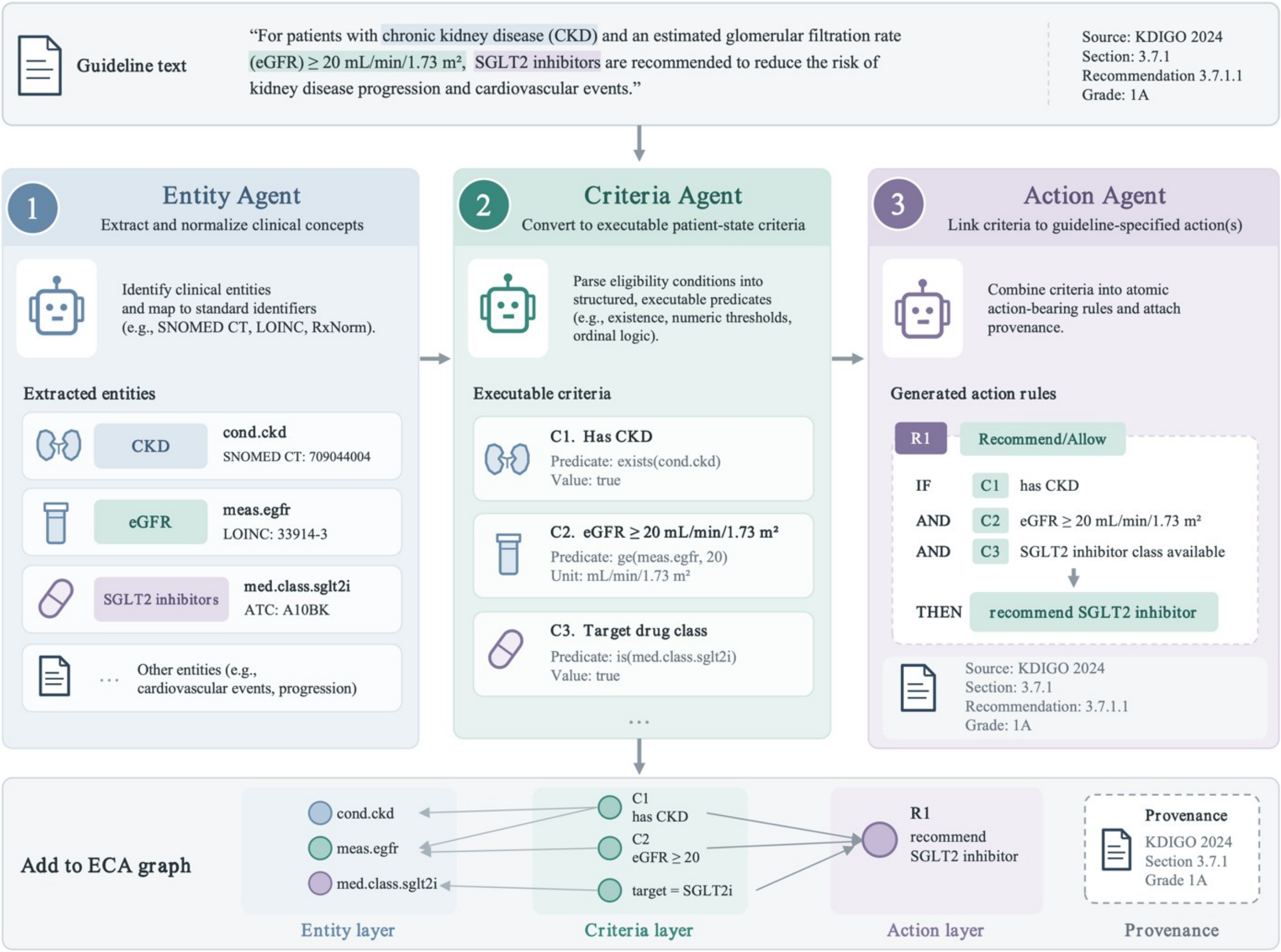

**Fig. 2 | Three-stage transformation from narrative guideline recommendation to executable ECA rules.** Narrative recommendation text is first processed by an Entity Agent, which extracts and normalises clinical concepts into stable entity identifiers (for example, eGFR → meas.egfr, CKD → cond.ckd, SGLT2 inhibitor → med.class.sglt2i). A Criteria Agent then converts the recommendation into executable patient-state criteria (for example, has CKD; eGFR ≥20 mL/min/1.73 $m^2$). Finally, an Action Agent links the satisfied criteria to a guideline-specified action, generating one or more provenance-preserving action-bearing rules (for example, if CKD and eGFR ≥20, allow/recommend SGLT2 inhibitor; if AKI, stop SGLT2 inhibitor). All rules retain traceability to the original source passage. The predicate is(med.class.sglt2i) represents drug availability, that is, whether an SGLT2 inhibitor can be prescribed at all; in the rule engine this condition is enabled by default.

**a**

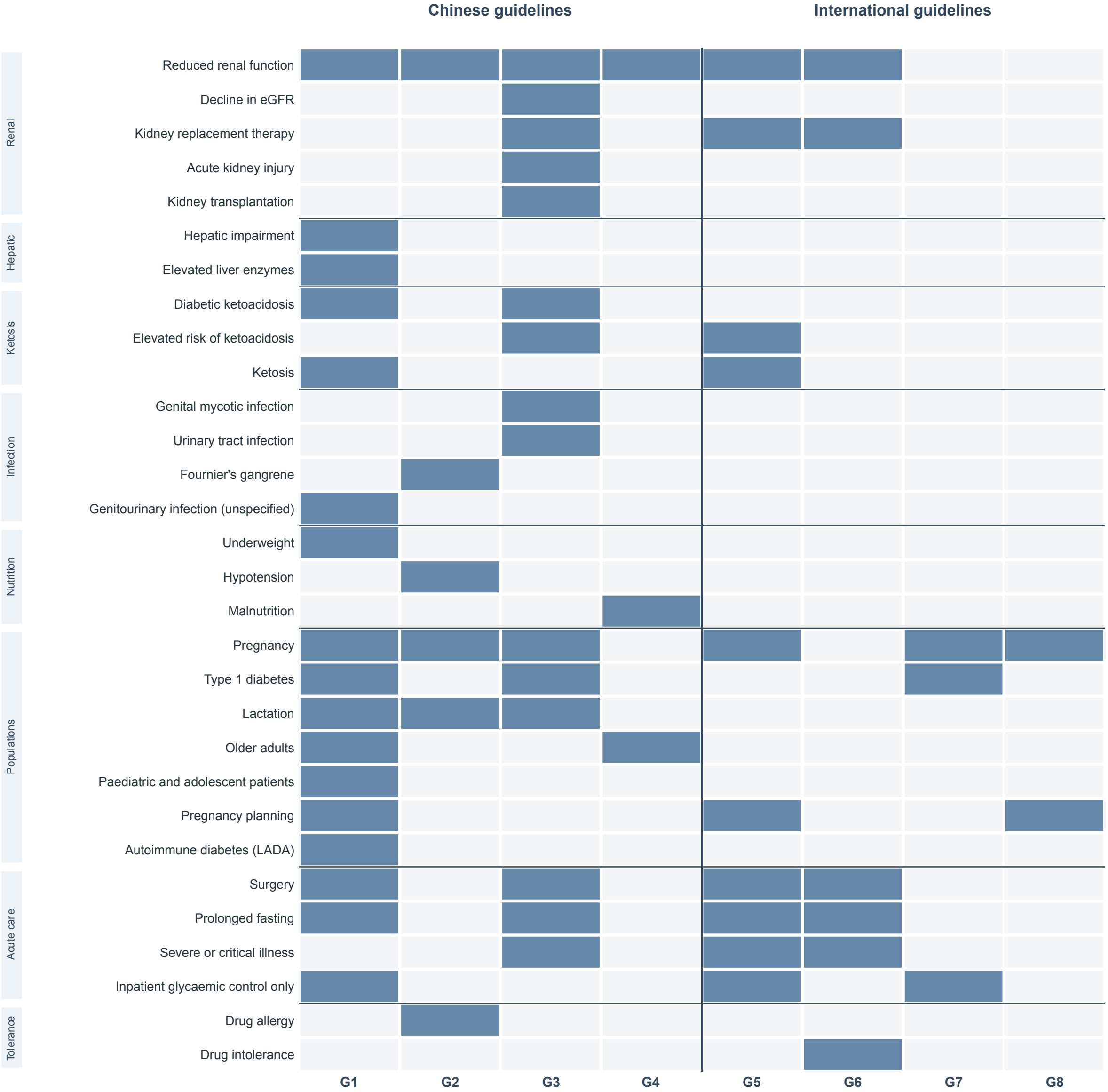

G1 Diabetes (CN) G2 Cardiology (CN) G3 Nephrology (CN) G4 Geriatrics (CN)

G5 ADA G6 KDIGO G7 ESC G8 AHA/ACC/HFSA

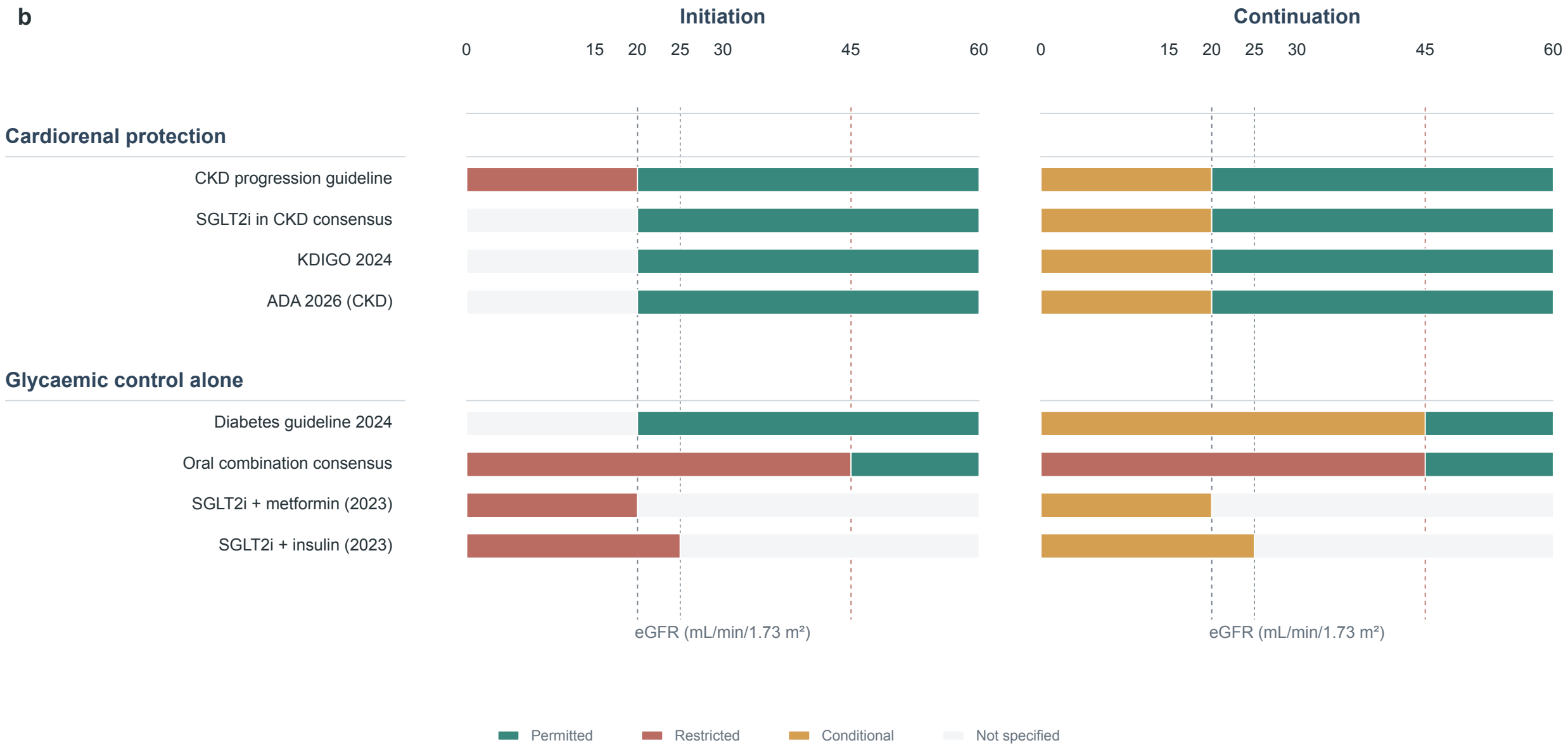

**Fig. 3 | Distribution and context dependency of guideline-based prescribing knowledge.** a, Distribution of 30 safety-related clinical scenarios across eight guideline source groups. Scenarios were derived from the criteria associated with SGLT2i-targeted restrictive prescribing rules and grouped into eight safety domains. Chinese guidance documents were grouped by clinical specialty, whereas international guidelines were grouped by guideline family. Filled cells indicate the presence of at least one qualifying rule addressing the corresponding scenario. b, Renal function-dependent prescribing actions stratified by therapeutic indication and treatment state. Horizontal bars indicate recommended actions across eGFR ranges for treatment initiation (left) and continuation (right). Colours distinguish permitted, restricted, conditional, and unspecified actions. Conditional actions require additional source-specific clinical criteria to be satisfied.

| | LLM-only | | | RAG | | | GCIG | | |
|---|---|---|---|---|---|---|---|---|---|
| **Model** | **MI** | **ID** | **FD** | **MI** | **ID** | **FD** | **MI** | **ID** | **FD** |
| Qwen3.5-27B | 4 | 2 | 2 | 2 | 1 | 4 | 1 | 0 | 3 |
| Qwen3.5-9B | 5 | 2 | 0 | 3 | 0 | 4 | 2 | 1 | 3 |
| Qwen3.5-4B | 9 | 0 | 2 | 6 | 0 | 12 | 3 | 1 | 4 |
| Qwen3-32B | 15 | 1 | 3 | 10 | 0 | 9 | 5 | 2 | 5 |
| Qwen3-14B | 30 | 9 | 1 | 13 | 0 | 12 | 2 | 0 | 5 |
| Qwen3-8B | 32 | 6 | 4 | 26 | 0 | 17 | 5 | 1 | 5 |
| DeepSeek-V3.2 | 2 | 0 | 5 | 2 | 0 | 5 | 2 | 0 | 3 |
| DeepSeek-V4.1-Flash | 12 | 0 | 2 | 1 | 0 | 5 | 2 | 0 | 3 |
| glm-5 | 1 | 2 | 3 | 1 | 2 | 3 | 0 | 0 | 4 |

Error rate (%): 0 25 50 75 100

**Fig. 4 | Clinical decision performance in the real-world case dataset.** Clinical decision errors across 9 language-model backbones evaluated on 92 decision instances from 77 patients under three inference approaches: LLM-only reasoning, retrieval-augmented generation (RAG), and the ECA graph-based computer-interpretable guideline (GCIG). MI, missed initiation ($n = 32$); ID, inappropriate discontinuation (n =

14); FD, failure to discontinue (n = 46). Numbers within cells indicate absolute error counts. Cell shading represents the error rate calculated relative to the number of instances with the corresponding reference decision. A shared colour scale (0–100%) is applied across all backbones, error categories, and inference approaches, with darker shading indicating higher error rates.

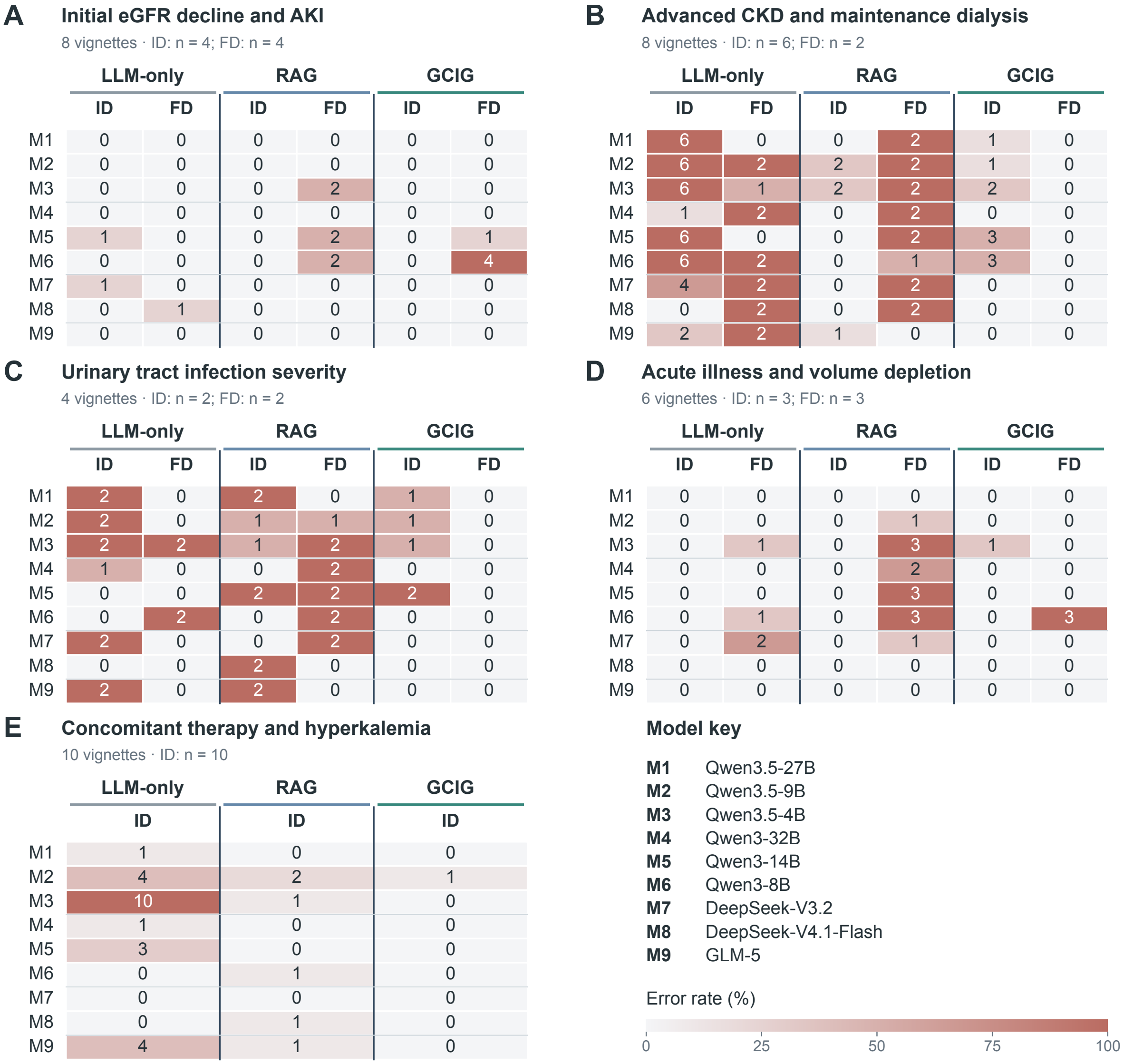

**A** **Initial eGFR decline and AKI**
8 vignettes · ID: n = 4; FD: n = 4

| | LLM-only | | RAG | | GCIG | |
|---|---|---|---|---|---|---|
| | ID | FD | ID | FD | ID | FD |
| M1 | 0 | 0 | 0 | 0 | 0 | 0 |
| M2 | 0 | 0 | 0 | 0 | 0 | 0 |
| M3 | 0 | 0 | 0 | 2 | 0 | 0 |
| M4 | 0 | 0 | 0 | 0 | 0 | 0 |
| M5 | 1 | 0 | 0 | 2 | 0 | 1 |
| M6 | 0 | 0 | 0 | 2 | 0 | 4 |
| M7 | 1 | 0 | 0 | 0 | 0 | 0 |
| M8 | 0 | 1 | 0 | 0 | 0 | 0 |
| M9 | 0 | 0 | 0 | 0 | 0 | 0 |

**B** **Advanced CKD and maintenance dialysis**
8 vignettes · ID: n = 6; FD: n = 2

| | LLM-only | | RAG | | GCIG | |
|---|---|---|---|---|---|---|
| | ID | FD | ID | FD | ID | FD |
| M1 | 6 | 0 | 0 | 2 | 1 | 0 |
| M2 | 6 | 2 | 2 | 2 | 1 | 0 |
| M3 | 6 | 1 | 2 | 2 | 2 | 0 |
| M4 | 1 | 2 | 0 | 2 | 0 | 0 |
| M5 | 6 | 0 | 0 | 2 | 3 | 0 |
| M6 | 6 | 2 | 0 | 1 | 3 | 0 |
| M7 | 4 | 2 | 0 | 2 | 0 | 0 |
| M8 | 0 | 2 | 0 | 2 | 0 | 0 |
| M9 | 2 | 2 | 1 | 0 | 0 | 0 |

**C** **Urinary tract infection severity**
4 vignettes · ID: n = 2; FD: n = 2

| | LLM-only | | RAG | | GCIG | |
|---|---|---|---|---|---|---|
| | ID | FD | ID | FD | ID | FD |
| M1 | 2 | 0 | 2 | 0 | 1 | 0 |
| M2 | 2 | 0 | 1 | 1 | 1 | 0 |
| M3 | 2 | 2 | 1 | 2 | 1 | 0 |
| M4 | 1 | 0 | 0 | 2 | 0 | 0 |
| M5 | 0 | 0 | 2 | 2 | 2 | 0 |
| M6 | 0 | 2 | 0 | 2 | 0 | 0 |
| M7 | 2 | 0 | 0 | 2 | 0 | 0 |
| M8 | 0 | 0 | 2 | 0 | 0 | 0 |
| M9 | 2 | 0 | 2 | 0 | 0 | 0 |

**D** **Acute illness and volume depletion**
6 vignettes · ID: n = 3; FD: n = 3

| | LLM-only | | RAG | | GCIG | |
|---|---|---|---|---|---|---|
| | ID | FD | ID | FD | ID | FD |
| M1 | 0 | 0 | 0 | 0 | 0 | 0 |
| M2 | 0 | 0 | 0 | 1 | 0 | 0 |
| M3 | 0 | 1 | 0 | 3 | 1 | 0 |
| M4 | 0 | 0 | 0 | 2 | 0 | 0 |
| M5 | 0 | 0 | 0 | 3 | 0 | 0 |
| M6 | 0 | 1 | 0 | 3 | 0 | 3 |
| M7 | 0 | 2 | 0 | 1 | 0 | 0 |
| M8 | 0 | 0 | 0 | 0 | 0 | 0 |
| M9 | 0 | 0 | 0 | 0 | 0 | 0 |

**E** **Concomitant therapy and hyperkalemia**
10 vignettes · ID: n = 10

| | LLM-only | RAG | GCIG |
|---|---|---|---|
| | ID | ID | ID |
| M1 | 1 | 0 | 0 |
| M2 | 4 | 2 | 1 |
| M3 | 10 | 1 | 0 |
| M4 | 1 | 0 | 0 |
| M5 | 3 | 0 | 0 |
| M6 | 0 | 1 | 0 |
| M7 | 0 | 0 | 0 |
| M8 | 0 | 1 | 0 |
| M9 | 4 | 1 | 0 |

**Model key**

| | |
|---|---|
| **M1** | Qwen3.5-27B |
| **M2** | Qwen3.5-9B |
| **M3** | Qwen3.5-4B |
| **M4** | Qwen3-32B |
| **M5** | Qwen3-14B |
| **M6** | Qwen3-8B |
| **M7** | DeepSeek-V3.2 |
| **M8** | DeepSeek-V4.1-Flash |
| **M9** | GLM-5 |

**Fig. 5 | Clinical decision performance across clinical vignettes.** Clinical decision errors across 9 language-model backbones evaluated on 36 clinical vignettes under three inference approaches: LLM-only reasoning, retrieval-augmented generation (RAG), and the ECA graph-based computer-interpretable guideline (GCIG). A–E, Five clinical domains: initial eGFR decline and acute kidney injury (A), advanced chronic kidney disease and maintenance dialysis (B), urinary tract infection severity (C), acute illness and volume depletion (D), and concomitant therapy and hyperkalaemia (E). ID, inappropriate discontinuation; FD, failure to discontinue. Category-specific denominators are indicated in each panel. FD is not shown in E because all vignettes in this domain had continuation as the reference decision. Numerical annotations indicate absolute error counts, and cell shading represents the corresponding error rates using a shared colour scale (0–100%). Darker shading indicates higher error rates. Model identifiers M1–M9 are defined in the model key.